\documentclass[10pt,twocolumn,letterpaper]{article}

\usepackage[pagenumbers]{cvpr} 

\usepackage{colortbl,tabularx}

\definecolor{cvprblue}{rgb}{0.21,0.49,0.74}
\usepackage[pagebackref,breaklinks,colorlinks,allcolors=cvprblue]{hyperref}

\def\confName{CVPR}
\def\confYear{2027}

\title{MaD-WAM: Unified Masked Discrete World-Action Modeling}

\author{Heng Yu\thanks{Equal contribution.},
Alan Zhang\footnotemark[1], David D. Yuan, Juze Zhang, Ehsan Adeli \\
Stanford University\\
{\tt\small \{yuheng,alanzal,davidy02,juze,eadeli\}@stanford.edu}
}

\makeatletter
\appto\@maketitle{\begin{minipage}{\textwidth}
  \centering
  \includegraphics[width=0.9\linewidth]{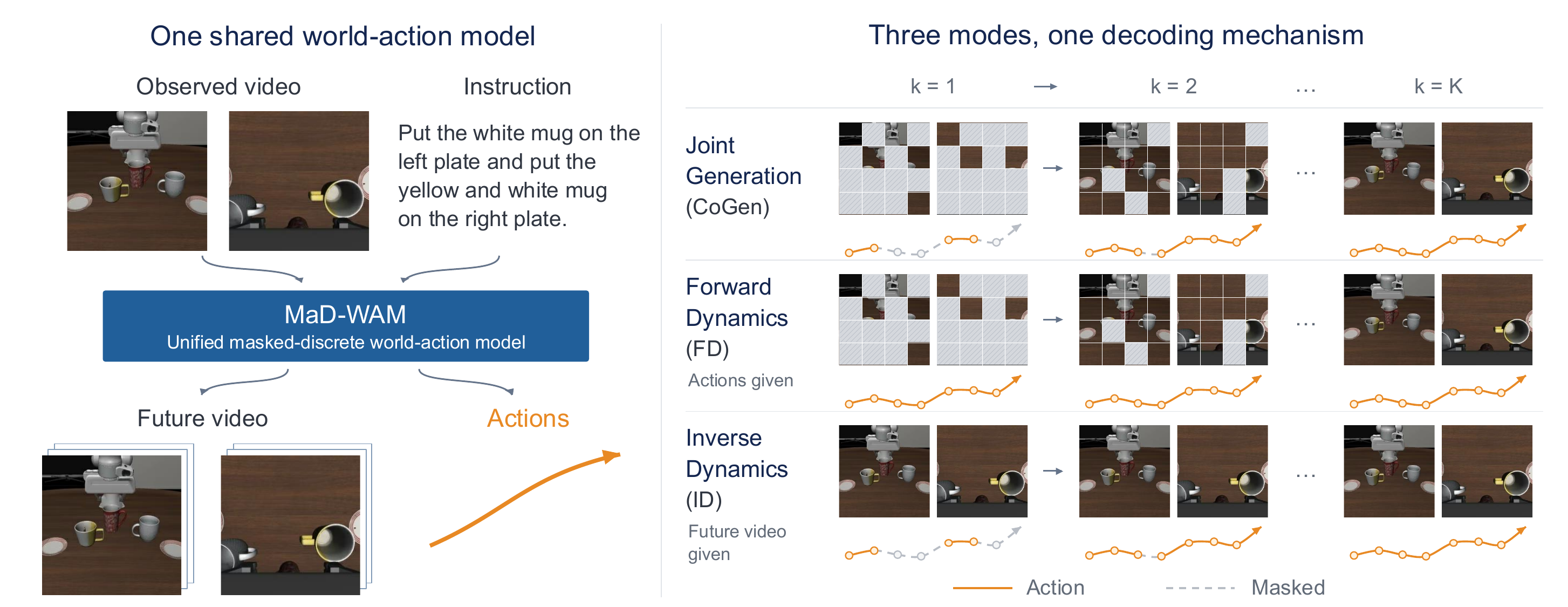}
  \captionsetup{hypcap=false}
  \captionof{figure}{\textbf{MaD-WAM overview.} One shared Transformer supports joint video--action generation (CoGen), action-conditioned video prediction (FD), and video-conditioned action inference (ID). Gray regions denote masked targets; orange curves denote schematic actions. Columns show decoding steps $k$, not environment time. LIBERO observations and masks illustrate the mechanism rather than model predictions.}
  \label{fig:teaser}
\end{minipage}
\par
\vspace{12pt}
}
\makeatother

\begin{document}
\maketitle
\begin{abstract}
Jointly modeling visual dynamics and robot actions offers a unified foundation for prediction and control.
A central challenge is to accommodate different conditioning directions and execution commitments within a common generative mechanism.
We introduce \textbf{MaD-WAM}, a \textbf{Unified Masked Discrete World-Action Model} that formulates these uses as conditional completion of a shared video--action sequence.
A single Transformer learns to reconstruct discrete video and action tokens with a shared categorical predictor.
Joint completion permits bidirectional video--action interaction, while modality-conditioned completion supports forward and inverse dynamics.
During execution, committed action tokens remain fixed while the model completes the remaining trajectory, enabling asynchronous control without RTC-specific training.
Evaluations on LIBERO and randomized-goal Push-T demonstrate competitive policy performance, effective forward prediction for planning and policy evaluation, and lower inverse-dynamics replay errors.
Physical bimanual experiments further demonstrate the framework's effectiveness in real-world control.
Controlled-delay experiments further show that video-first completion improves success over joint decoding at larger delays under matched decoding budgets, highlighting the value of visual prediction for action continuation under execution commitments.
\end{abstract}
    
\section{Introduction}
\label{sec:intro}

World--action modeling connects visual prediction with robot control by learning how actions and observations evolve together~\cite{li2026lingbot, ye2026dreamzero, rhoda2026dva}.
A robot trajectory records both the commands that drive an interaction and the visual changes that follow.
Modeling this relationship supports several complementary uses: generating actions together with a predicted future, anticipating the consequences of a supplied action sequence, and inferring actions from a desired visual transition.
These capabilities allow a learned model to support control, planning, and action reconstruction through different conditional views of the same interaction.

Recent work has demonstrated the potential of unified world--action modeling.
UVA~\cite{li2025uva} and UWM~\cite{zhu2025uwm} support multiple prediction and control tasks through decoupled or coupled video--action diffusion, while MMaDA-VLA~\cite{liu2026mmadavla} and SUAVE~\cite{syed2026suave} bring visual and action generation into a shared discrete sequence.
In the latter models, causal dependencies across modality blocks organize information flow from visual goals to actions.
A unified world--action model can answer complementary queries over the same interaction: predicting visual outcomes from supplied actions and reconstructing actions from given visual transitions.
During execution, the available conditions may also include an action prefix already committed to execution.
These settings motivate a common generation mechanism that accommodates changes in prediction direction and partially specified trajectories.

We introduce \textbf{MaD-WAM}, a \textbf{Unified Masked Discrete World-Action Model} that formulates these complementary uses as conditional completion of a shared video--action sequence (\cref{fig:teaser}).
Multi-view video and robot actions are represented as discrete tokens and reconstructed by one Transformer with a shared categorical predictor.
During joint completion, future video and action tokens can attend to one another.
The same reconstruction framework supports \textbf{co-generation (CoGen)} of both modalities, \textbf{forward dynamics (FD)} conditioned on supplied actions, and \textbf{inverse dynamics (ID)} conditioned on visual transitions.
These capabilities share model parameters and an iterative completion procedure, allowing video and actions to exchange their roles as conditions and prediction targets.

The same completion framework supports real-time chunking (RTC), which overlaps execution of the current action chunk with generation of the next~\cite{black2025rtc}.
MaD-WAM treats actions already committed to execution as fixed conditions and completes the remaining video--action sequence.
This allows the shared generator to incorporate execution constraints directly through its existing masked completion mechanism, without RTC-specific training or fine-tuning.


Our contributions are threefold:
\begin{itemize}
  \item \textbf{Unified discrete world--action completion.} We formulate video and action generation as conditional completion of a shared discrete sequence. A single Transformer and categorical predictor support joint generation and conditional prediction in either direction, with bidirectional video--action interaction during joint completion.
  \item \textbf{Completion under execution commitments.} We extend the same mechanism to asynchronous control by conditioning on committed actions, without RTC-specific training. Under matched decoding budgets, video-first completion improves success over joint decoding at larger delays.
  \item \textbf{Evaluation across prediction and control.} Experiments on LIBERO, randomized-goal Push-T, and physical bimanual tasks demonstrate competitive policy performance, effective visual prediction for planning and policy evaluation, and accurate action reconstruction, supporting the utility of shared completion.
\end{itemize}

\section{Related Work}
\label{sec:rw}

\noindent\textbf{World--action modeling for prediction and control.}
Predictive world models learn visual dynamics for planning, candidate-action selection, and policy evaluation~\cite{iris2022,wu2024ivideogpt,du2023unipi,qi2025gpc,quevedo2025worldgym,lu2026driftworld,li2026dworldeval}.
Video pretraining supplies transferable interaction representations~\cite{wu2023gr1,ren2025videoworld,videoworld22026,gao2026dreamdojo,openhumanwam2026}, while latent-action learning provides an alternative route from unlabeled videos to control~\cite{ye2024lapa,jin2026sala}.
Unified world--action models couple visual prediction and action generation through shared representations or interacting generative streams~\cite{li2025uva,zhu2025uwm,shen2025videovla,kim2026cosmospolicy,bi2025motus,motubrain2026,ye2026dreamzero,li2026lingbot}.
Recent formulations explore composable dynamics programs and multiple conditioning interfaces~\cite{yu2026openwam,wang2026openwam,xu2026uniwam,p3wam2026}, including cycle reconstruction between video and actions~\cite{yang2026cyclewam}.
The predicted variables increasingly include geometry and touch~\cite{tian2026uniflowwam,e052026,huang2026mdfpp,fang2026batwam}, while language, programs, and persistent semantic state connect local prediction with longer-horizon reasoning~\cite{uniwalm2026,aw02026,cogwam2026,last2026}.
Other studies examine visual-feature forecasting and alignment~\cite{gawm2026,fred2026,swam2026}, or adapt predictive representations at deployment~\cite{worldagen2026}.
Together, these approaches motivate modeling prediction and control as complementary queries over robot interaction.

\noindent\textbf{Masked discrete generation for robot learning.}
Categorical diffusion and masked prediction reconstruct corrupted discrete variables~\cite{austin2021d3pm,sedd2023,sahoo2024mdlm,llada2025}, enabling iterative parallel generation of visual tokens~\cite{vqdiffusion2021,chang2022maskgit,muse2023,yu2023magvit,yuan2025lumos}.
Multimodal models extend discrete reconstruction across images and language~\cite{swerdlow2025unidisc,yang2025mmada,nlduni2026}; related unified architectures combine autoregression with discrete or continuous diffusion~\cite{showo2024,showo22025,transfusion2024}.
In decision making, trajectory masks support different combinations of observed and predicted variables~\cite{carroll2022flexibit,wu2023mtm}.
Token-based robot policies use scalar discretization or learned and compressed action representations~\cite{brohan2023rt2,kim2024openvla,pertsch2025fast,lee2024vqbet,carp2024,liu2026oat}.
Discrete diffusion connects video pretraining with policy learning~\cite{vpdd2024}, and masked action generators enable parallel prediction and iterative refinement~\cite{liang2025ddvla,wen2025lladavla,dvla2025,mgp2025}.
Further developments introduce temporal blocks and structured action masking~\cite{blockvla2026,tbdvla2026,tsmaskvla2026}, alternative discrete corruption processes~\cite{e02025}, and reinforcement learning over denoising trajectories~\cite{dvlarl2026}.
Parallel autoregressive decoding offers a separate efficiency route~\cite{song2025pdvla,song2025ceedvla}.
These developments provide a foundation for learning executable behavior through discrete reconstruction and flexible conditioning.

\noindent\textbf{Unified masked video--action models.}
Predicting visual goals or future representations alongside actions has been explored through autoregressive generation, auxiliary forecasting, and joint world--policy learning~\cite{cen2025worldvla,wang2025univla,cotvla2025,dreamvla2025,rynnvla2025}.
Masked visual-action conditioning also provides a spatial interface to world prediction~\cite{alzayer2026mva}.
Recent models integrate masked visual and action generation, exploring cross-modal dependencies and modality-dependent decoding schedules~\cite{chen2025udvla,liu2026mmadavla,liang2025mmact}; a shared diffusion backbone can also support continuous action representations~\cite{wang2026concertina}.
SUAVE~\cite{syed2026suave} unifies visual-goal and action generation within a shared discrete sequence.
Its block-causal layout allows action tokens to attend to visual goals, but prevents goal tokens from attending to actions.
MaD-WAM supports action-conditioned video prediction and video-conditioned action reconstruction within the same discrete completion framework, with bidirectional video--action interaction during joint completion.
Dynin-Robotics~\cite{lee2026dynin} learns action, next-observation, goal-state, and trajectory-understanding predictions, and composes trained target spans at inference for joint action--next-state decoding.
Complementary research studies which future targets deserve supervision~\cite{mogap2026,supervision2026,deltawam2026,hu2026tacsushi}, how much future computation is needed at deployment~\cite{yuan2026fastwam,zhang2026w2a,zhao2026fasterwam,elasticwam2026,wu2026turbowam,wang2026anystep}, and whether imagined outcomes support reliable candidate selection~\cite{wise2026,headroom2026}.
MaD-WAM includes joint completion of multi-frame video and action sequences directly in training, with a shared categorical predictor and iterative completion procedure across conditioning settings.

\noindent\textbf{Asynchronous execution and action completion.}
Asynchronous control must reconcile generation latency with actions already scheduled for execution.
Prior approaches promote continuity through candidate resampling~\cite{liu2025bid}, inference-time inpainting~\cite{black2025rtc}, or native discrete completion~\cite{wang2026discretertc,tbdvla2026}.
Other methods learn prefix conditioning and continuation during training~\cite{black2025trainingrtc,wang2026remac,liu2026legato}, anticipate execution-time states and observations~\cite{tang2025vlash,jiang2026futurertc}, or prioritize near-term actions through a horizon-dependent generation schedule~\cite{lu2026faster}.
Streaming world--action models connect continuous execution with visual prediction and incremental plan updates~\cite{huang2026streamingwam,ren2026streamingwam}.
MaD-WAM incorporates execution commitments into its existing video--action completion framework: committed action tokens remain fixed while the model completes the remaining actions and, when required, future video.
This extends the same generation procedure from modality-level conditioning to partially specified trajectories, without RTC-specific training or fine-tuning.

\section{Method}
\label{sec:method}

MaD-WAM formulates world--action modeling as conditional completion of a discrete interaction sequence.
A shared Transformer reconstructs unknown video and action tokens conditioned on observations, supplied action sequences, or committed action prefixes.
Implementation details are provided in the supplementary material.

\begin{figure*}[t]
  \centering
  \includegraphics[width=\textwidth]{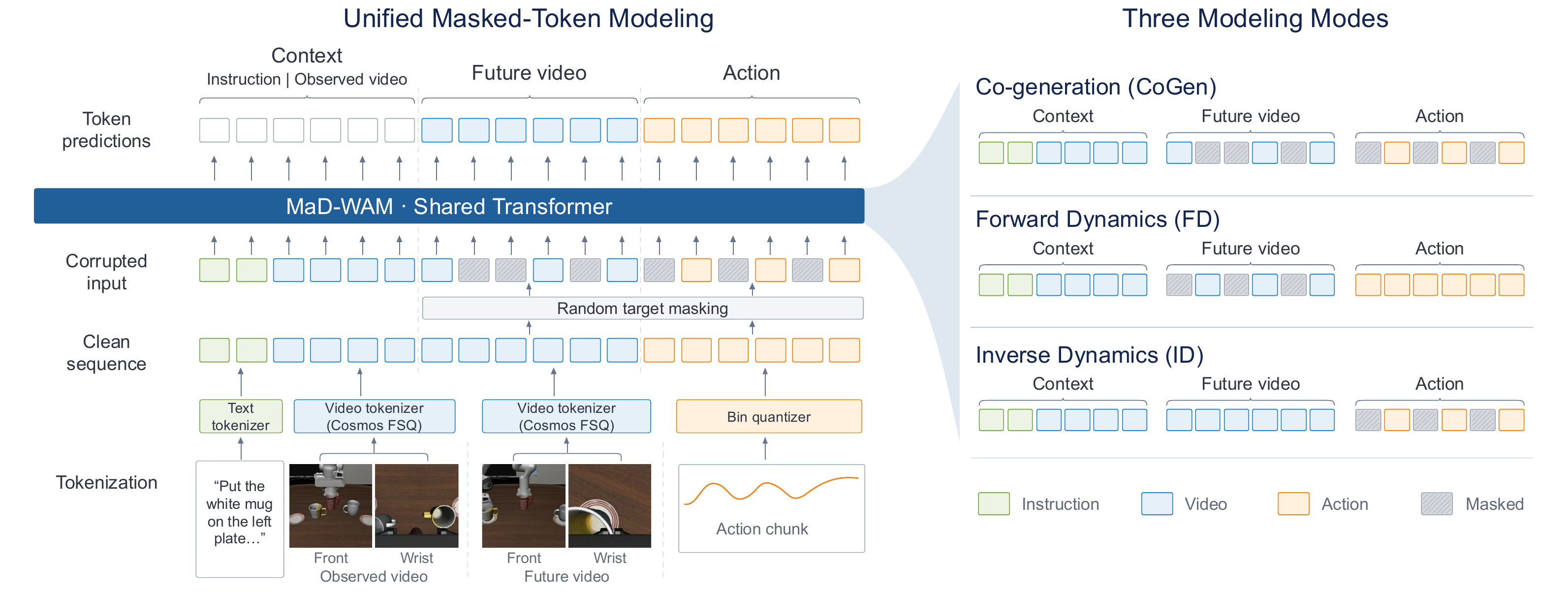}
  \caption{\textbf{MaD-WAM method overview.} Instruction, observed and future video, and actions form a discrete sequence. A shared Transformer predicts tokens from the corrupted input. Right: CoGen masks video and action targets; FD masks video with actions supplied; ID masks actions with future video supplied. LIBERO front and wrist views illustrate tokenization. Token counts and masks are schematic; proprioceptive tokens and structural delimiters are omitted.}
  \label{fig:architecture}
\end{figure*}

\subsection{Discrete World--Action Representation}
\label{sec:representation}

Consider an interaction window containing $H$ actions $a_{t:t+H-1}\in\mathbb{R}^{H\times D}$ and associated multi-view observations.
Let $\mathcal{V}^{-}$ and $\mathcal{V}^{+}$ denote observed and future visual tokens, and let $\mathcal{A}$ contain the $HD$ action tokens.
We form
\begin{equation}
  X=[C,\mathcal{V}^{+},\mathcal{A}],\qquad
  C=[\mathcal{I},\mathcal{P},\mathcal{V}^{-}],
  \label{eq:sequence-layout}
\end{equation}
where $\mathcal{I}$ and $\mathcal{P}$ are instruction and current proprioceptive tokens; structural delimiters are omitted.
The context $C$ remains observed, while future video and actions can each serve as conditions or prediction targets.

A frozen Cosmos tokenizer~\cite{nvidia2025cosmos} maps each camera stream to discrete spatiotemporal codes, which are concatenated in a fixed camera order.
Actions are normalized per control dimension, uniformly quantized into $B$ bins, and serialized first by time and then by dimension.
Decoding maps each action token to its bin center in command space.
Proprioception is quantized similarly, and instructions use the inherited text tokenizer.
Visual, action, and proprioceptive codes occupy disjoint vocabulary ranges within the shared sequence.

\subsection{Unified Masked World--Action Modeling}
\label{sec:masked-training}

\noindent\textbf{Conditional reconstruction.}
Let $J_v$ and $J_a$ index future-video and action content tokens.
A completion request specifies target positions $\mathcal{T}\subseteq J_v\cup J_a$; positions outside $\mathcal{T}$ supply its conditions.
During training, we sample a mask ratio and a subset $\mathcal{M}\subseteq\mathcal{T}$, producing
\begin{equation}
  \widetilde{x}_i=
  \begin{cases}
    \texttt{[MASK]},& i\in\mathcal{M},\\
    x_i,& i\notin\mathcal{M}.
  \end{cases}
  \label{eq:token-corruption}
\end{equation}
Unmasked target tokens remain visible alongside the supplied conditions, exposing the model to partially completed sequences.
Instruction, state, and delimiter tokens are excluded from reconstruction.

\noindent\textbf{Shared categorical prediction.}
Initialized from Lumos-1~\cite{yuan2025lumos}, one embedding table, Transformer, and output matrix process every completion configuration.
Given $\widetilde X$ and attention visibility $S$, the predictor produces $p_\theta(x_i\mid\widetilde X;S)$, with the softmax restricted to the vocabulary of the target modality.

For each training sample $b$ in a minibatch, let $J_{b,m}$ index the content positions of modality $m\in\{v,a\}$.
The set $\mathcal{M}_m=\{(b,i):i\in\mathcal{M}_b\cap J_{b,m}\}$ collects its masked positions across the batch.
We minimize the sum of the mean masked-token cross-entropy losses for video and actions:
\begin{equation}
  \mathcal{L}(\theta)=
  -\sum_{m\in\{v,a\}}
  \frac{\displaystyle\sum_{(b,i)\in\mathcal{M}_m}
    \log p_\theta(x_{b,i}\mid\widetilde X_b;S_b)}
  {\max(1,|\mathcal{M}_m|)}.
  \label{eq:masked-objective}
\end{equation}
An empty modality contributes zero.
Normalizing video and action losses separately prevents their different token counts from setting the relative loss weight.
The shared reconstruction objective covers both joint video--action completion and prediction conditioned on either modality.
This objective follows masked generative modeling~\cite{chang2022maskgit,yuan2025lumos}, with connections to absorbing-state discrete diffusion~\cite{austin2021d3pm,sahoo2024mdlm}.

\noindent\textbf{Conditioning visibility.}
Attention specifies information flow independently of which target tokens are corrupted.
Observed context does not attend to future targets, while future video and actions each use bidirectional attention within their own block.
Joint completion permits both directions of cross-modal interaction.
Modality-conditioned completion allows targets to read the supplied modality while blocking the reverse path.
For a given conditioning configuration, attention visibility remains fixed across masking draws and decoding steps, so newly completed tokens condition subsequent predictions through the same permitted paths.

\subsection{Conditional Generation via Iterative Completion}
\label{sec:conditional-generation}

At inference, all requested target positions begin masked and supplied conditions remain fixed.
Each decoding step consists of one Transformer forward pass that predicts all unresolved positions in parallel, proposing the most probable token and using its probability as confidence.
Following confidence-based masked generation~\cite{chang2022maskgit}, we accept the highest-confidence predictions within each modality according to a cosine completion schedule.
Accepted tokens remain fixed and provide additional context for subsequent steps; all remaining positions are completed in the final step.

The same completion procedure supports the following conditioning configurations:
\begin{equation}
  \begin{aligned}
    \mathrm{CoGen}:&\quad (\mathcal{V}^{+},\mathcal{A})\mid C,\\
    \mathrm{FD}:&\quad \mathcal{V}^{+}\mid(C,\mathcal{A}),\\
    \mathrm{ID}:&\quad \mathcal{A}\mid(C,\mathcal{V}^{+}).
  \end{aligned}
  \label{eq:task-interfaces}
\end{equation}
For closed-loop control, we execute a prefix of the generated action chunk and repeat completion using newly acquired observations.

\subsection{Completion under Execution Commitments}
\label{sec:rtc-method}

\begin{figure}[t]
  \centering
  \includegraphics[width=\linewidth]{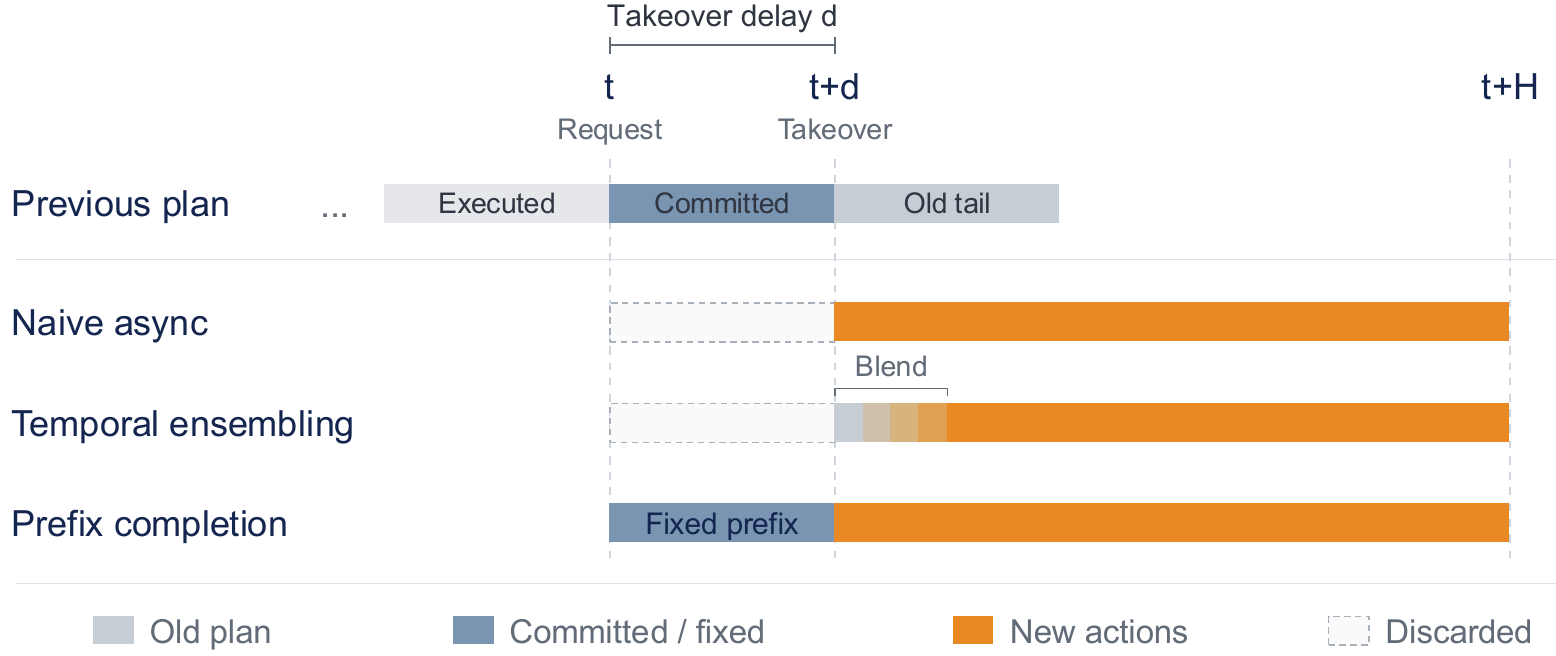}
  \caption{\textbf{Asynchronous action-chunk execution.} The takeover delay $d$ counts control steps executed between the planning request and takeover. The previous plan (gray) supplies the committed prefix (blue). Naive asynchronous execution discards the new prediction's elapsed prefix (dashed outline); temporal ensembling additionally blends old and new commands at takeover where overlap remains. Prefix completion conditions on committed actions and executes only the completed suffix (orange).}
  \label{fig:rtc-strategies}
\end{figure}

As illustrated in \cref{fig:rtc-strategies}, naive asynchronous execution generates a new chunk independently of committed actions and discards its elapsed prefix at takeover~\cite{black2025rtc}.
Temporal ensembling blends overlapping action predictions after generation~\cite{zhao2023act,black2025rtc}.
Following RTC and discrete inpainting~\cite{black2025rtc,wang2026discretertc}, MaD-WAM implements prefix completion by incorporating committed actions as conditions during generation.
For a request issued at control step $t$ with horizon $H$ and scheduled takeover at $t+d$, where $0\leq d<H$, the previous plan supplies commands $u_{t:t+d-1}$.
We quantize this prefix as $\mathcal{A}^{\mathrm{com}}_t=Q(u_{t:t+d-1})$ and preserve its tokens throughout decoding, while initially masking the remaining actions and future video.
With the CoGen visibility layout, the completion request becomes
\begin{equation}
 (\mathcal{V}^{+}_t,\mathcal{A}_{t,d:H-1})
 \mid(C_t,\mathcal{A}^{\mathrm{com}}_t),
 \label{eq:rtc-completion}
\end{equation}
where $\mathcal{A}_{t,d:H-1}$ denotes tokens for the uncommitted action slots.
At $t+d$, execution switches from the previous plan to the completed suffix, preserving temporal alignment without replaying the committed prefix.
Prefix completion extends the same framework from modality-level conditioning to partially specified action sequences, without RTC-specific training.

\section{Experiments}
\label{sec:experiments}

We evaluate MaD-WAM on simulation and physical manipulation tasks across policy execution, forward and inverse dynamics, and asynchronous control.

\subsection{Experimental Setup}
\label{sec:exp-setup}

\noindent\textbf{Benchmarks and real-world tasks.}
We evaluate MaD-WAM on two simulation benchmarks and two real-world manipulation tasks.

\noindent\emph{LIBERO.} This benchmark~\cite{liu2023libero} evaluates language-conditioned manipulation across Spatial, Object, Goal, and Long suites, which vary spatial relations, objects, goals, and sequential structure.
We report policy performance on all four suites and use LIBERO-Long for detailed dynamics and delay studies.
Its ten extended manipulation tasks provide 500 demonstrations with external and wrist-camera views, proprioception, and seven-dimensional actions.

\noindent\emph{Push-T.} We use the vision-based, randomized-goal Push-T setting of GPC~\cite{qi2025gpc}, also adopted by DriftWorld~\cite{lu2026driftworld}.
A circular pusher must translate and rotate a T-shaped block into a target region whose position and orientation are sampled at each episode reset.
Inputs are top-down RGB images and pusher position, and actions are two-dimensional position targets.
Expert demonstrations and action-perturbed rollouts support both task-directed control and dynamics evaluation.

\noindent\emph{Real-world tasks.} We additionally collect Cube-in-Cup and Pen-on-Plate demonstrations on a dual-Franka Research 3 platform using GELLO teleoperation~\cite{wu2023gello}.
In Cube-in-Cup, one arm moves a cup to the center of the table, after which the other arm places a Rubik's cube inside it.
In Pen-on-Plate, one arm removes the cover from a plate.
The other arm retrieves a pen from a pen holder and places it on the plate, after which the first arm replaces the cover to complete the task.
The recordings contain three RGB views, robot states, and commands; training uses 100 successful demonstrations per task.

\noindent\textbf{Training setup.}
MaD-WAM uses a frozen Cosmos visual tokenizer and a predictor initialized from Lumos-1.
Our unified training recipe samples joint video--action completion (CoGen) and modality-conditioned completion (FD and ID), using a shared predictor and masked reconstruction objective.
Within each simulation benchmark, policy and dynamics evaluations use the same jointly trained checkpoint.
The RTC study reuses the LIBERO checkpoint without additional training.
Demonstrations supervise all configurations; on LIBERO and Push-T, additional simulator rollouts collected under perturbed actions provide further supervision for forward and inverse dynamics.
More details are provided in the supplementary material.

\noindent\textbf{Evaluation metrics.}
LIBERO and physical-robot policies are evaluated by task success rate; RTC compares success rates under injected execution delays.
Push-T policy execution and planning use the maximum normalized goal coverage in each episode:
\begin{equation}
  R_e=\max_t\min\!\left(\frac{c_{e,t}}{0.95},1\right),
  \qquad c_{e,t}=\frac{|B_{e,t}\cap G_e|}{|G_e|},
  \label{eq:pusht-coverage}
\end{equation}
where $B_{e,t}$ is the block region at time $t$ in episode $e$, and $G_e$ is that episode's fixed goal region.
We report the mean of $R_e$ over evaluation episodes.
For world-model-based policy evaluation, we report policy-level mean absolute error (MAE)~\cite{lee2026beckmann}, averaging the absolute differences between imagined and simulator mean coverage scores across policies.
Inverse dynamics is evaluated by replaying predicted actions and comparing the resulting state trajectories with the reference, using end-effector position and orientation errors on LIBERO and T-block corner error on Push-T, supplemented by pusher and block position and block orientation errors.

\subsection{Co-Generation for Robot Control}
\label{sec:exp-cogen}

\begin{figure}[t]
  \centering
  \includegraphics[width=\columnwidth]{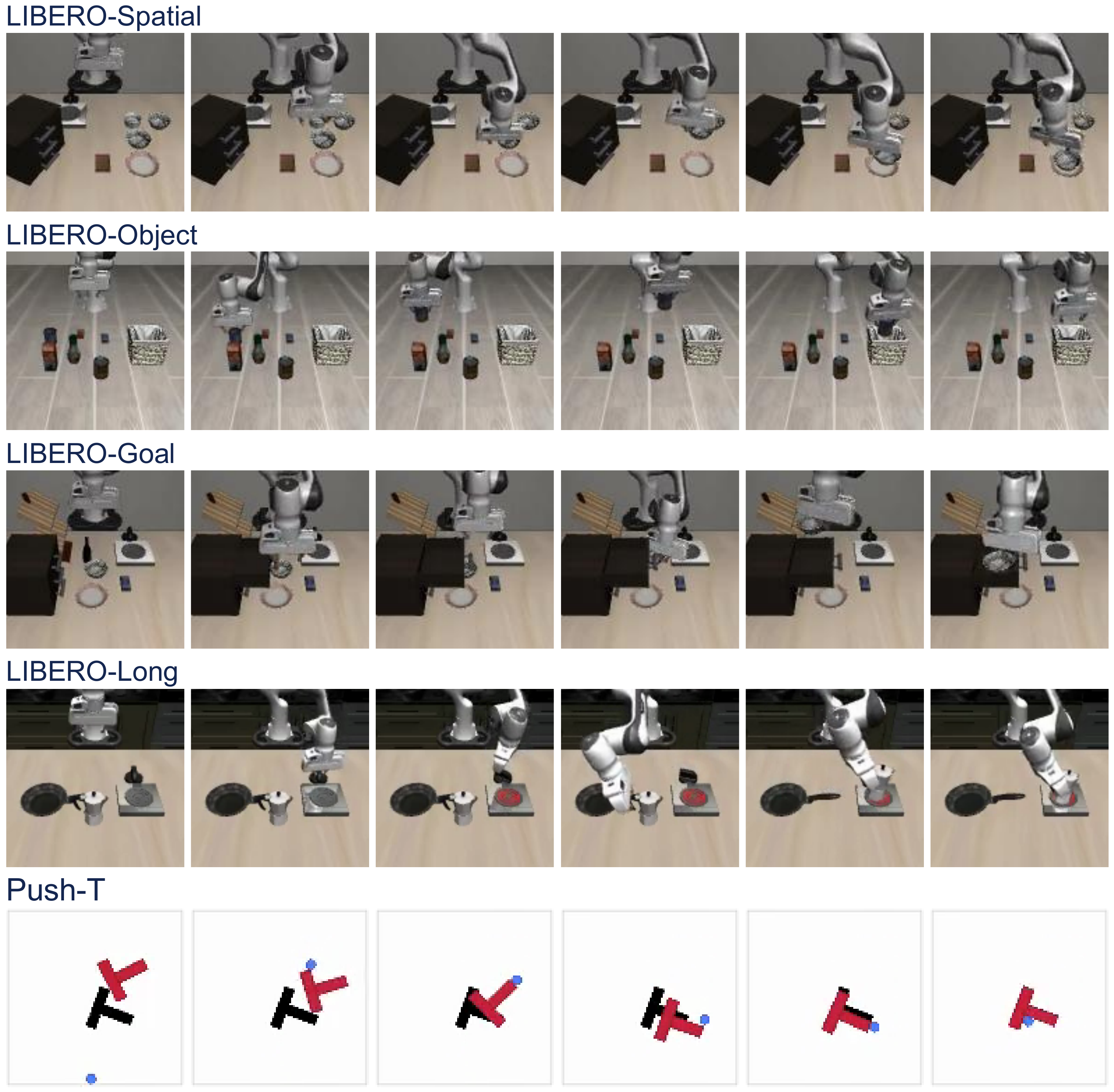}
  \caption{\textbf{Illustrative key stages of policy execution in simulation.}
  Representative tasks from the four LIBERO suites and randomized-goal Push-T.
  Each row progresses from left to right.}
  \label{fig:simulation-key-stages}
\end{figure}

For closed-loop control, CoGen jointly generates future video and actions from observed context; the robot executes an action prefix and replans from new observations.
\Cref{fig:simulation-key-stages} illustrates key execution stages on LIBERO and Push-T.

\begin{table}[t]
  \centering
  \caption{\textbf{LIBERO policy success rates} (\%, higher is better).
  Gray rows denote discrete-diffusion action generation.
  MaD-WAM reports means $\pm$ SE.
  Bold marks the best mean in each column.
  $^{*}$UWM was retrained by the SUAVE authors.
  $^{\dagger}$Average recomputed from reported suite scores.
  DDVLA reports best-seed scores.}
  \label{tab:libero-policy-reference}
  \footnotesize
  \setlength{\tabcolsep}{0.5pt}
  \renewcommand{\arraystretch}{1.08}
  \begin{tabularx}{\columnwidth}{l*{5}{>{\centering\arraybackslash}X}}
    \toprule
    Method & Spatial & Object & Goal & Long & Avg. \\
    \midrule
    DP~\cite{chi2023diffusionpolicy}
      & $78.3$ & $92.5$ & $68.3$ & $50.5$ & $72.4$ \\
    OpenVLA~\cite{kim2024openvla}
      & $84.7$ & $88.4$ & $79.2$ & $53.7$ & $76.5$ \\
    CoT-VLA~\cite{cotvla2025}
      & $87.5$ & $91.6$ & $87.6$ & $69.0$ & $83.9^{\dagger}$ \\
    UWM$^{*}$~\cite{zhu2025uwm}
      & $84.0$ & $84.4$ & $87.4$ & $84.0$ & $85.0$ \\
    UniVLA~\cite{wang2025univla}
      & $94.2$ & $97.2$ & $92.4$ & $91.8$ & $93.9$ \\
    $\pi_{0.5}$~\cite{physicalintelligence2025pi05}
      & $\mathbf{98.8}$ & $98.2$ & $98.0$ & $92.4$ & $96.9$ \\
    \midrule
    \rowcolor[gray]{0.92}
    DDVLA~\cite{liang2025ddvla}
      & $97.2$ & $99.4$ & $96.8$ & $92.2$ & $96.4$ \\
    \rowcolor[gray]{0.92}
    dVLA~\cite{dvla2025}
      & $97.4$ & $97.9$ & $\mathbf{98.2}$ & $92.2$ & $96.4$ \\
    \rowcolor[gray]{0.92}
    SUAVE~\cite{syed2026suave}
      & $90.6$ & $99.4$ & $98.0$ & $95.4$ & $95.9$ \\
    \rowcolor[gray]{0.92}
    MMaDA-VLA~\cite{liu2026mmadavla}
      & $\mathbf{98.8}$ & $\mathbf{99.8}$ & $98.0$ & $95.2$ & $98.0$ \\
    \midrule
    \rowcolor[gray]{0.92}
    \textbf{MaD-WAM}
      & $97.8{\scriptstyle\pm0.9}$ & $99.2{\scriptstyle\pm0.6}$ & $\mathbf{98.2}{\scriptstyle\pm1.2}$ & $\mathbf{97.0}{\scriptstyle\pm1.0}$ & $\mathbf{98.1}{\scriptstyle\pm0.5}$ \\
    \bottomrule
  \end{tabularx}
\end{table}

\noindent\textbf{LIBERO policy performance.}
MaD-WAM achieves competitive performance across the four LIBERO suites, with a higher average success rate than the discrete-diffusion baselines in \cref{tab:libero-policy-reference}.
Baseline results follow the training and evaluation protocols of their respective sources.

\noindent\textbf{Push-T policy performance.}
On randomized-goal Push-T, MaD-WAM achieves a coverage score of 0.846, outperforming the strongest baseline in \cref{tab:pusht-policy-placeholder}, UVA fine-tuned on data from this setting, by 11.3\% in relative terms.

\begin{table}[t]
  \centering
  \small
  \setlength{\tabcolsep}{4pt}
  \caption{\textbf{Control on randomized-goal Push-T.} Mean maximum
  normalized goal coverage; higher is better. $\dagger$: results from
  GPC~\cite{qi2025gpc}, Table~II.}
  \label{tab:pusht-policy-placeholder}
  \begin{tabular}{@{}lc@{}}
    \toprule
    Method & Score $\uparrow$ \\
    \midrule
    Diffusion Policy~\cite{chi2023diffusionpolicy}$^\dagger$ & 0.642 \\
    V-GPS~\cite{nakamoto2025vgps}$^\dagger$ & 0.620 \\
    LaDi-WM~\cite{huang2025ladiwm}$^\dagger$ & 0.683 \\
    DreamerV3~\cite{hafner2025dreamerv3} (GPC adaptation)$^\dagger$ & 0.649 \\
    GPC-RANK~\cite{qi2025gpc}$^\dagger$ & 0.739 \\
    UVA~\cite{li2025uva} & 0.760 \\
    \midrule
    MaD-WAM & \textbf{0.846} \\
    \bottomrule
  \end{tabular}
\end{table}

\subsection{Forward Dynamics for Planning and Policy Evaluation}
\label{sec:exp-fd}

We evaluate action-conditioned visual prediction on randomized-goal Push-T through two uses: selecting actions for planning and estimating policy performance from imagined rollouts.

\noindent\textbf{Candidate-action planning.}
A frozen diffusion policy proposes candidate action sequences, and the world model predicts their visual consequences.
The planner selects the sequence whose predicted block pose best matches the goal, executes an action prefix, and replans from updated observations.
The no-world-model baseline executes an unranked proposal.
All planning comparisons use the same proposal policy and execution protocol; the simulator oracle replaces model predictions with true simulated outcomes.
MaD-WAM improves planning coverage from 0.621 with unranked execution to 0.720 (\cref{tab:p1}).

\noindent\textbf{Imagined policy evaluation.}
We evaluate ten diffusion-policy checkpoints spanning different stages of one training run, with 100 episodes per policy.
Starting from the true initial frame, each policy acts on predicted observations in closed loop, and estimated T-block poses provide its imagined coverage score.
For policy $i$, let $\hat s_i$ and $s_i$ denote its mean imagined and simulator scores; we measure their agreement using the MAE $\frac{1}{10}\sum_i|\hat s_i-s_i|$.
MaD-WAM achieves the lowest MAE among the evaluated models (\cref{tab:p2}).

\begin{table}[t]
  \centering
  \caption{\textbf{Forward dynamics on Push-T.} (a) Planning coverage.
  (b) MAE between imagined and simulator mean policy scores.
  Simulator oracle uses true simulated outcomes. Bold marks the best
  non-oracle results; underline marks the second best in (a).}
  \label{tab:pusht-fd}
  \small
  \setlength{\tabcolsep}{3pt}
  \renewcommand{\thesubtable}{(\alph{subtable})}
  \captionsetup[subtable]{labelformat=simple,font=small,position=top,
    justification=centering,singlelinecheck=false}
  \begin{subtable}[t]{0.54\linewidth}
    \centering
    \caption{Planning}
    \label{tab:p1}
    \begin{tabular*}{\linewidth}{@{\extracolsep{\fill}}lc@{}}
      \toprule
      World model & Coverage $\uparrow$ \\
      \midrule
      No world model & 0.621 \\
      UVA~\cite{li2025uva} & 0.641 \\
      GPC~\cite{qi2025gpc} & 0.709 \\
      DriftWorld~\cite{lu2026driftworld} & \textbf{0.743} \\
      \midrule
      MaD-WAM        & \underline{0.720} \\
      \midrule
      \textit{Simulator oracle} & \textit{0.756} \\
      \bottomrule
    \end{tabular*}
  \end{subtable}\hfill
  \begin{subtable}[t]{0.42\linewidth}
    \centering
    \caption{Policy evaluation}
    \label{tab:p2}
    \begin{tabular*}{\linewidth}{@{\extracolsep{\fill}}lc@{}}
      \toprule
      World model & MAE $\downarrow$ \\
      \midrule
      WorldGym~\cite{quevedo2025worldgym} & 0.0251 \\
      UVA~\cite{li2025uva} & 0.1350 \\
      GPC~\cite{qi2025gpc} & 0.0562 \\
      DriftWorld~\cite{lu2026driftworld} & 0.0196 \\
      \midrule
      MaD-WAM           & \textbf{0.0176} \\
      \bottomrule
    \end{tabular*}
  \end{subtable}
\end{table}

\subsection{Inverse Dynamics from Visual Transitions}
\label{sec:exp-id}

Given recorded future observations, each model predicts an action chunk, which we replay open-loop from the reference simulator state.
We compare the resulting state trajectory with the reference trajectory at matching times.

\noindent\textbf{LIBERO-Long reconstruction.}
We evaluate 423 replay-verified policy-rollout clips and a mixed set of 424 clips containing equal numbers of policy-rollout and perturbed-action trajectories, both with a 32-step scoring horizon (see supplementary material).
The mixed set tests reconstruction beyond the unperturbed policy trajectories.
MaD-WAM achieves the lowest mean position and rotation errors on both sets (\cref{tab:id-libero}).
Relative to the strongest baseline on each set, it reduces position error by 33.3\% on policy rollouts and 41.2\% on the mixed set.


\noindent\textbf{Push-T reconstruction.}
On randomized-goal Push-T, we evaluate 200 held-out policy-rollout clips, with UVA and UWM fine-tuned on data from this setting.
MaD-WAM achieves a T-block corner error of 1.53, a 72.1\% reduction relative to the strongest baseline, and the lowest errors on the remaining position and orientation metrics (\cref{tab:id-pusht}).


\begin{table}[t]
  \centering
  \caption{\textbf{Inverse dynamics on LIBERO-Long.}
  Mean end-effector errors over 32 steps on 423 policy-rollout clips and
  424 mixed clips (212 policy-rollout and 212 perturbed-action clips).}
  \label{tab:id-libero}
  \small
  \setlength{\tabcolsep}{3pt}
  \begin{tabular*}{\columnwidth}{@{\extracolsep{\fill}}lcccc@{}}
    \toprule
          & \multicolumn{2}{c}{Policy rollouts} & \multicolumn{2}{c}{Mixed rollouts} \\
    \cmidrule(lr){2-3} \cmidrule(lr){4-5}
    Model & Pos. (cm) $\downarrow$ & Rot. ($^\circ$) $\downarrow$
          & Pos. (cm) $\downarrow$ & Rot. ($^\circ$) $\downarrow$ \\
    \midrule
    UVA~\cite{li2025uva} & 1.545 & 1.647 & 1.855 & 2.094 \\
    UWM~\cite{zhu2025uwm} & 1.564 & 2.950 & 3.153 & 3.853 \\
    \midrule
    MaD-WAM & \textbf{1.030} & \textbf{1.548} & \textbf{1.091} & \textbf{1.572} \\
    \bottomrule
  \end{tabular*}
\end{table}


\begin{table}[t]
  \centering
  \caption{\textbf{Inverse dynamics on Push-T.} Trajectory error when each
  model's predicted actions are replayed in the simulator, on 200 held-out
  clips. Corner error is the primary metric.
  Corner and position errors are measured in the simulator's 512-unit coordinate system.
  UVA and UWM are fine-tuned on our Push-T data.}
  \label{tab:id-pusht}
  \footnotesize
  \setlength{\tabcolsep}{3pt}
  \begin{tabular*}{\columnwidth}{@{\extracolsep{\fill}}lcccc@{}}
    \toprule
    Model & Corner $\downarrow$ & Pusher $\downarrow$ & Block $\downarrow$ & Angle ($^\circ$) $\downarrow$ \\
    \midrule
    UVA~\cite{li2025uva} & 6.29 & 5.85 & 5.35 & 3.06 \\
    UWM~\cite{zhu2025uwm} & 5.48 & 5.01 & 4.68 & 2.55 \\
    \midrule
    MaD-WAM & \textbf{1.53} & \textbf{1.58} & \textbf{1.35} & \textbf{0.63} \\
    \bottomrule
  \end{tabular*}
\end{table}

\subsection{Real-World Manipulation}
\label{sec:exp-realrobot}

\begin{figure}[t]
  \centering
  \includegraphics[width=0.95\columnwidth]{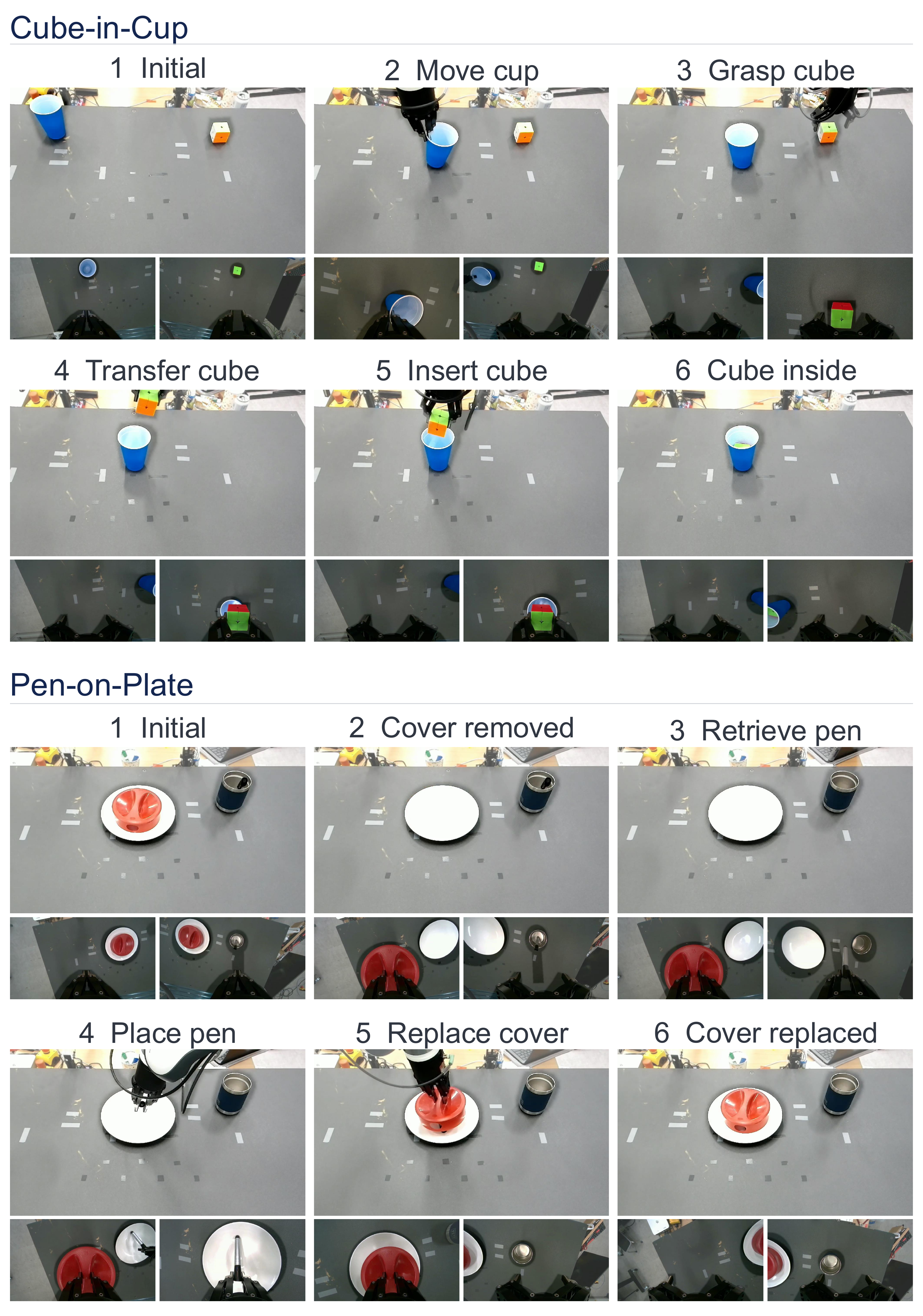}
  \caption{\textbf{Illustrative key stages of real-world policy execution.}
  Cube-in-Cup (top) and Pen-on-Plate (bottom), with stages 1--6 read left to right across two rows for each task.
  Each stage pairs a main-camera image with two synchronized wrist-camera views below.
  Backgrounds are attenuated for visual clarity.}
  \label{fig:realrobot-key-stages}
\end{figure}

We evaluate MaD-WAM on Cube-in-Cup and Pen-on-Plate, two physical manipulation tasks requiring sequential coordination between the arms.
For each task, we train MaD-WAM and fine-tune $\pi_{0.5}$~\cite{physicalintelligence2025pi05} using the same 100 successful demonstrations.
Deployment uses prefix-completion RTC (\cref{sec:exp-rtc}) to overlap CoGen inference with execution.
Success requires completing the full task sequence, including cover replacement after pen placement in Pen-on-Plate.
MaD-WAM achieves higher success than $\pi_{0.5}$ on both tasks (\cref{tab:realrobot-policy}).
\Cref{fig:realrobot-key-stages} illustrates the key stages of policy execution on both tasks.

\begin{table}[t]
  \centering
  \caption{\textbf{Real-world manipulation success rates}
  (\%, higher is better). Each method is evaluated over 30 trials per task.
  Bold marks the best result on each task.}
  \label{tab:realrobot-policy}
  \small
  \setlength{\tabcolsep}{4pt}
  \begin{tabular}{@{}lcc@{}}
    \toprule
    Method & Cube-in-Cup & Pen-on-Plate \\
    \midrule
    $\pi_{0.5}$~\cite{physicalintelligence2025pi05} & 83.3 & 76.7 \\
    \midrule
    MaD-WAM & \textbf{93.3} & \textbf{83.3} \\
    \bottomrule
  \end{tabular}
\end{table}

\subsection{Asynchronous Execution via Prefix Completion}
\label{sec:exp-rtc}

\begin{figure*}[t]
  \centering
  \includegraphics[width=0.95\textwidth]{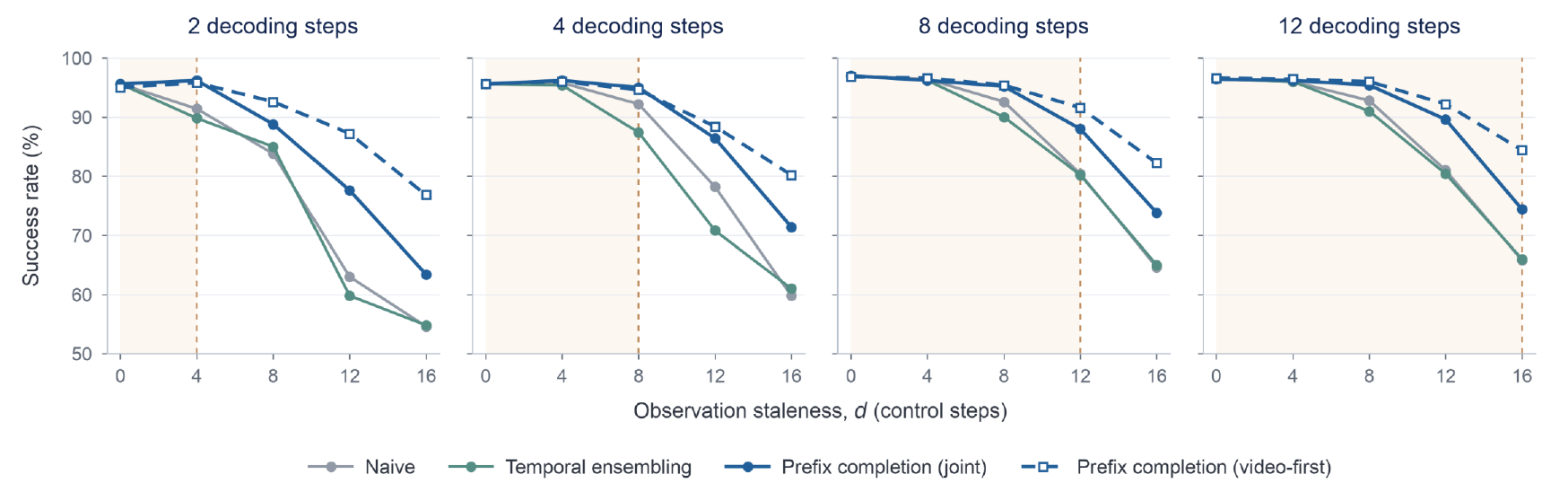}
  \caption{\textbf{RTC on LIBERO-Long.}
  Panels fix the decoding budget; each step is one Transformer forward pass.
  The horizontal axis gives takeover delay $d$ in control steps.
  Dashed lines mark approximate joint-decoding latency: shaded regions require pauses; to the right, execution continues with staler observations.
  The three joint-decoding configurations coincide at $d=0$.}
  \label{fig:rtc-budget-results}
\end{figure*}

On LIBERO-Long, we compare naive asynchronous execution, temporal ensembling, and prefix completion with joint or video-first decoding using the same frozen checkpoint.
The first three follow \cref{fig:rtc-strategies}.
Video-first decoding completes video with uncommitted actions masked, then fixes the video and generates the action suffix; committed actions remain fixed, and each stage receives half the decoding budget.
At 20\,Hz, the controller replans every 16 control steps with a 32-step action horizon.
\Cref{fig:rtc-budget-results} compares budgets of 2, 4, 8, and 12 steps while varying $d$, the number of control steps executed between request and takeover, from 0 to 16 (0--800\,ms).
At $d=0$, the first three configurations coincide with synchronous joint decoding, while video-first retains its two-stage order.

\noindent\textbf{Waiting and observation staleness.}
Measured joint-decoding latencies correspond approximately to 4, 8, 12, and 16 control steps for budgets of 2, 4, 8, and 12 decoding steps, respectively.
The dashed references mark the shortest pause-free takeover delay under this approximation.
Shorter delays require waiting; longer delays add observation staleness while the previous plan continues executing.

\noindent\textbf{Prefix conditioning and decoding order.}
At matched budgets, joint prefix completion outperforms naive execution at $d=8,12,16$; temporal ensembling provides no consistent gains.
Joint and video-first decoding perform similarly at $d=0$, but video-first improves success at $d=12,16$ across all budgets, gaining 8.4--13.4 percentage points at $d=16$.
These results suggest that video-first completion is particularly useful under delayed execution, consistent with forward-dynamics grounding in LingBot-VA~\cite{li2026lingbot}.
This benefit comes from changing the completion order within the same frozen model, without RTC-specific retraining.

\noindent\textbf{Refinement and latency.}
Larger decoding budgets improve long-delay performance but require longer takeover delays to avoid pauses.
Among evaluated pause-free configurations, two-step joint prefix completion achieves the highest observed success.
Beyond the timing references, additional staleness generally reduces success and may require retries or corrective actions; continuous execution therefore need not shorten task completion time.

\subsection{Ablation on Decoding Steps}
\label{sec:exp-ablations}

\begin{table}[t]
  \centering
  \caption{\textbf{Effect of decoding steps.} CoGen policy performance
  on LIBERO-Long and randomized-goal Push-T. Higher is better;
  bold marks the best result for each benchmark.}
  \label{tab:decoding-steps}
  \small
  \setlength{\tabcolsep}{3pt}
  \begin{tabular}{@{}lccccc@{}}
    \toprule
    Decoding steps & 2 & 4 & 8 & 12 & 16 \\
    \midrule
    LIBERO-Long (\%) & 95.6 & 95.6 & \textbf{97.0} & 96.4 & 96.0 \\
    Push-T score & 0.835 & \textbf{0.846} & 0.826 & 0.829 & 0.827 \\
    \bottomrule
  \end{tabular}
\end{table}

Across budgets of 2--16 decoding steps, CoGen performance peaks at eight steps on LIBERO-Long and four on randomized-goal Push-T (\cref{tab:decoding-steps}).
Two steps trail these peaks by only 1.4 percentage points in success rate and 0.011 in coverage score, respectively; increasing the budget beyond the peak yields no further improvement.
The LIBERO-Long sweep uses no injected delay ($d=0$), matching the joint-decoding baseline in \cref{fig:rtc-budget-results} at shared budgets.


\section{Conclusion}

We presented MaD-WAM, a unified masked discrete model supporting joint video--action generation and conditional prediction in either direction through shared token completion.
Conditioning on committed actions enables asynchronous control without RTC-specific training.
Experiments on LIBERO, randomized-goal Push-T, and physical bimanual tasks demonstrate competitive policy performance, effective visual prediction, and accurate action reconstruction.
Under matched decoding budgets, video-first completion improves success over joint decoding at larger delays, highlighting the value of generation order under execution commitments.
These results support conditional completion as a common interface for world--action modeling and robot control.


\section*{LLM Usage Statement}
The authors directed the research, defined its objectives, and made all final methodological and experimental decisions. We used Claude (Anthropic), ChatGPT (OpenAI), and Codex (OpenAI) to assist with literature review, technical discussions, code implementation and debugging, launching and monitoring compute jobs, result analysis, figure preparation, and manuscript drafting and revision. Figure-related assistance included generating and refining schematic drafts and developing plotting and layout scripts. The authors reviewed and verified all scientific content, citations, and reported results, and take full responsibility for the paper.

{
    \small
    \bibliographystyle{ieeenat_fullname}
    \bibliography{main}
}


\end{document}